\documentclass[11pt,letterpaper]{article}
\usepackage[T1]{fontenc}
\usepackage{lmodern,microtype,amsmath,amssymb,amsthm,booktabs,graphicx,xcolor}
\usepackage[margin=1in,top=.82in,bottom=.86in]{geometry}
\usepackage[round,authoryear]{natbib}
\usepackage[font=small,labelfont=bf]{caption}
\usepackage{hyperref}
\definecolor{teal}{HTML}{176D65}
\hypersetup{colorlinks=true,linkcolor=teal,citecolor=teal,urlcolor=teal,pdfauthor={Ivan Krivorotov, Egor Maximov, Aleksei Merkelov, Vasiliy Alekseev, Valentin Beliaev, Nikita Arsenin, Dmitry Bocharov, Aleksei Goncharov},pdftitle={Compressing Gated DeltaNet States with a Shared Value Basis and an Adaptive Residual}}
\newcommand{\T}{^{\mathsf T}}
\newcommand{\R}{\mathbb R}
\newcommand{\F}{_{\mathrm F}}
\newtheorem{proposition}{Proposition}
\theoremstyle{definition}
\newtheorem{algorithm}{Algorithm}
\begin{document}
\begin{center}
{\Large\bfseries Compressing Gated DeltaNet States with a\\[3pt] Shared Value Basis and an Adaptive Residual\par}
\vspace{6pt}
\textsuperscript{1}Ivan~Krivorotov\quad \textsuperscript{1}Egor~Maximov\quad \textsuperscript{1}Aleksei~Merkelov\quad \textsuperscript{1}Vasiliy~Alekseev\\[3pt]
\textsuperscript{1}Valentin~Beliaev\quad \textsuperscript{2}Nikita~Arsenin\quad \textsuperscript{2}Dmitry~Bocharov\quad \textsuperscript{1}Aleksei~Goncharov\\[5pt]
{\small \textsuperscript{1}MIL Team\qquad\textsuperscript{2}DAIMLD}
\end{center}
\begin{abstract}
Gated DeltaNet maintains a recurrent state matrix for every active request. With the model weights fixed, we calibrate a value basis shared across layers and requests and pair it with a low-rank residual that adapts during generation. Each write introduces at most one new direction. The model reads from the updated factors before reducing the residual by spectral truncation (Spectral) or a single plane rotation (Plane). On Qwen3.5-2B, sharing uses 11.4\% less persistent recurrent storage at batch eight than a fully adaptive factorization matched for FP32 storage at batch one. The fully adaptive control scores slightly higher on RULER and similarly on LongBench. Packing the coefficients in INT8 gives $9.17\times$ compression relative to dense FP32 states at batch eight, including bases and scales. With 4K prompt budgets, Spectral and Plane score 0.09 and 0.26 points below dense on RULER, respectively, and both are within 0.11 points on LongBench. On Qwen3.5-4B at batch one, Plane compresses the recurrent states by $7.21\times$ and scores 0.04 points below dense on RULER and 0.12 below on LongBench. At batch 64 on Qwen3.5-2B, INT8 Plane reaches $9.49\times$ compression with near-dense decode throughput under CUDA Graph replay.
\end{abstract}

\section{Introduction}
A Gated DeltaNet head updates a matrix that maps keys to values \citep{yang2025gdn}. During generation each query reads a single vector, yet each request carries the whole matrix through every recurrent layer. In Qwen3.5-2B \citep{qwen2026}, these matrices occupy 18\,MiB per request in FP32. Thirty-two active requests require 576\,MiB for this component alone. The cost is independent of sequence length and grows linearly with concurrency.

Reducing the value dimension presents a choice. A fixed basis can be shared across requests, while a basis maintained for each request can absorb directions introduced by its own writes. We allocate rank to both. The shared basis captures squared readout energy on the calibration prompts. Each request spends a smaller adaptive rank on writes outside that span.

\begin{itemize}
\item We combine a basis calibrated on recurrent readouts and shared across layers and requests with a request-specific residual in its orthogonal complement. The representation retains all key channels.
\item We show that the Gated DeltaNet update projected onto a fixed value basis is closed. With identical recurrent inputs, exact arithmetic and matched initialization, the shared coefficients follow the corresponding dense projection independently of the residual reduction.
\item We exploit the rank-one write to expand the residual by at most one direction per token. After reading from the expanded factors, \emph{Spectral} uses a small eigensystem to choose a direction to discard and \emph{Plane} searches two-dimensional rotations involving the incoming direction. Both start from a single conversion of each layer's terminal prompt state.
\end{itemize}

On Qwen3.5-2B, Spectral and Plane score 0.09 and 0.26 points below dense on RULER 4K, respectively. Both are within 0.11 points of dense on the LongBench macro average. At the same single-request storage budget, the shared representation saves 11.4\% of persistent storage at batch size eight relative to a fully adaptive control. At that batch size the control scores slightly higher on RULER and comparably on LongBench. We measure full-model latency in eager execution at small batches and with CUDA Graphs up to batch size 64, including the conversion from a dense prompt state to compact factors.

\section{Related Work}
\label{sec:related}
\subsection{From attention to recurrent matrix memory}
Self-attention stores keys and values by token position \citep{transformer}. Linear attention accumulates key--value outer products in a fast-weight matrix \citep{katharopoulos2020linear,fast1992,ba2016fastweights,schlag2021fastweights}. DeltaNet corrects earlier associations and Gated DeltaNet adds learned decay \citep{yang2024deltanet,yang2025gdn}. RetNet, gated linear attention, and state-space models also maintain a fixed-size state for each request \citep{sun2023retnet,yang2024gla,gu2022s4,gu2024mamba,dao2024mamba2}.

\subsection{Reducing the dimension of the active state}
Effective rank varies across recurrent heads. \citet{sun2026rank} use rank and norm to select heads for pruning, while \citet{nazari2026state} use rank-revealing QR to select key and query channels. SPARE fits a fixed projection to recurrent-state second moments for each layer and head. In Gated DeltaNet it projects keys and queries into that subspace \citep{wan2026spare}. An \href{https://arxiv.org/html/2611.07552v1\#S4.F4}{earlier ablation} found higher associative retrieval accuracy with key-side PCA than with value-side PCA at matched per-head ranks and a 12\,MiB state budget. Our value representation gives novel writes a route outside the calibrated span. A request can store those writes in its adaptive residual while retaining all key channels.

SinkState fits low-rank factors to each request's terminal prefill state and chooses the retained rank by thresholding its singular values. During decoding it buffers writes, updates the leading subspace by local SVD and consolidates the remaining components asynchronously on the CPU \citep{jiang2026sinkstate}. Our residual likewise adapts to the request. We also reserve a fixed set of value directions selected for their squared readout energy during calibration. Requests and groups of layers reuse this basis, whereas its coefficients and the residual factors belong to the individual request and layer. A low-energy component within the shared span can therefore survive truncation of the residual. Section~\ref{sec:ablation} tests this property and compares storage with fully adaptive factors as the batch grows.

\subsection{Quantizing recurrent states}
Rounding a recurrent state changes the input to its next update. Early low-precision RNNs quantized recurrent activations \citep{hubara}. For Mamba, Quamba quantizes the selective scan \citep{quamba}, Quamba2 stores its state cache in eight bits \citep{quamba2}, and Q-Mamba uses state- and channel-wise scales for four-bit caches \citep{qmamba}. LinQuant uses transformations that preserve the prefill computation in full precision before quantizing its operands \citep{linquant}.

Delta-rule methods differ in where and when they spend precision. DAMP retains selected key channels in FP16 \citep{damp}, and STEPQuant assigns mixed precision according to error persistence and readout sensitivity \citep{yao2026stepquant}. LeapQuant and PACE round periodically, allowing writes to accumulate between quantization steps \citep{leapquant,pace}. \citet{li2026preserving} collect writes lost to rounding in a low-rank bypass and periodically merge them into the quantized matrix. Low-discrepancy dither also limits rounding-error accumulation \citep{dither}. Our residual tracks value directions outside the shared basis, including writes large enough to survive rounding. We quantize the coefficients in both subspaces. Section~\ref{sec:evaluation} compares quality and state storage with STEPQuant on Qwen3.5-2B and PACE-4 on Qwen3.5-4B.

\subsection{Compressing reads, writes and checkpoints}
ReplaySSM buffers recent inputs so that several outputs share one checkpoint update \citep{replayssm}. SketchSSM keeps full-state writes and precomputes readouts on a calibrated query basis, reducing how often decoding reads the full matrix \citep{kwon2026sketchssm}. Our basis describes the value directions in those readouts. DASC uses estimated retention horizons to omit units from saved prefix states and reconstructs them on reuse by zero-filling or replaying a short suffix \citep{yu2026dasc}. We measure the bytes that remain live between decode steps and report whole-request latency separately.

\section{A shared core and an adaptive residual}
\label{sec:method}
For one recurrent head let $S\in\R^{d_k\times d_v}$. Write $k$ for the normalized key, $q$ for the scaled query, $v$ for the value, $\alpha$ for the decay, and $\beta$ for the write gate. Given a represented incoming state $\widehat S$, the gated delta update \citep{schlag2021fastweights,yang2025gdn} and readout are
\begin{equation}
 S^+=\alpha\widehat S+\beta k(v-\alpha\widehat S\T k)\T,\qquad y=(S^+)\T q.
 \label{eq:update}
\end{equation}
We retain a factorization
\begin{equation}
 \widehat S=CE\T+BU\T,\qquad E\T E=I_c,\quad U\T U=I_r,\quad E\T U=0.
 \label{eq:rep}
\end{equation}
Here $E$ and $U$ have $d_v$ rows, and $C$ and $B$ have $d_k$ rows. $E$ is shared across requests and a group of layers at a given head index. $C$, $B$ and $U$ belong to one layer, head and request.

The update is affine in the incoming state, with linear part given by left multiplication by $\alpha(I-\beta kk\T)$ and a write term $\beta kv\T$. A fixed value projection acts on the right, so it commutes with the linear part and projects the write to $\beta k(v\T E)$. This gives a closed recurrence for the shared coefficients while retaining the full key and query vectors. The write contributes at most one new value direction to the residual.

\paragraph{Calibration.}
We collect the native recurrent readout vectors $y_i$ before downstream gating and projection, pooling the same head index over each group of three recurrent layers. The leading $c$ eigenvectors of $\sum_i y_i y_i\T$ minimize $\sum_i\|(I-EE\T)y_i\|_2^2$ over orthonormal $E$ \citep{jolliffe2016pca}. The objective weights state directions by their contribution to the observed query readouts $y_i=S_i\T q_i$. A direction can carry substantial state energy and contribute little under those queries. The fit is optimal on these readouts, and its utility on future prompts depends on their alignment with $E$. The prompt fit and decode reductions measure local state approximation error in the Frobenius norm. We accumulate the uncentered readout second moments and compute their eigendecompositions in FP64, then store $E$ in FP32. Calibration uses 16 documents of 2,048 tokens per checkpoint from the FineWeb corpus family \citep{penedo2024fineweb}. Model weights stay fixed.

\paragraph{Prompt processing.}
Native chunkwise prefill \citep{yang2024deltanet,yang2025gdn} produces all prompt outputs and each layer's terminal state $S_T$. Before releasing that state we form $C=S_TE$ and fit $U$ to the right subspace of $R=S_T-CE\T$. Our randomized fit uses a Gaussian sketch of width 16, three power iterations and repeated orthogonalization \citep{halko2011}. After projecting $U$ into the complement of $E$ and orthonormalizing, we refit $B=RU$. Even for $r=8$ the initial residual can have rank 115 when $d_k=d_v=128$ and $c=13$. This approximate endpoint fit is a different problem from maintaining a rank-eight residual after a single write. The prompt logits, including the distribution for the first generated token, come from native prefill. Subsequent tokens read the compact state.

\paragraph{Updating and reading the factors.}
Let $p=E\T v$, $s=U\T v$, and $w=v-Ep-Us$. If $\rho=\|w\|_2>0$, define $u=w/\rho$. Substitution in Eq.~\eqref{eq:update} gives
\begin{align}
 C^+&=\alpha C+\beta k(p-\alpha C\T k)\T, &
 A&=\alpha B+\beta k(s-\alpha B\T k)\T, \nonumber\\
 X&=[A,\ \beta\rho k], &
 V&=[U,\ u].\label{eq:expand}
\end{align}
Thus $S^+=C^+E\T+XV\T$ and $y=E(C^+)\T q+VX\T q$. If $\rho=0$, we omit the extra column. Only an innovation outside both spans requires a rank decision. These identities hold in exact arithmetic for the represented incoming state. They give the effect of the current write on the readout even when a subsequent rank reduction discards part of that write.

\begin{proposition}[Invariance of the shared projection]
\label{prop:shared-projection}
Let $S_t$ be the dense state of one head and let $C_t$ follow the core update in Eq.~\eqref{eq:expand}. Suppose $E$ is fixed and orthonormal, $C_0=S_0E$, and both recurrences receive identical keys, values, decays and write gates. In exact arithmetic, $C_t=S_tE$ at every step. If $U_t\T E=0$, the represented state also satisfies $\widehat S_tE=S_tE$.
\end{proposition}
\begin{proof}
Set $A_t=\alpha_t(I-\beta_t k_t k_t\T)$. The dense state projected onto $E$ satisfies
\[
 S_tE=A_t(S_{t-1}E)+\beta_t k_t(v_t\T E).
\]
The core follows the same affine update, so $C_t=S_tE$ by induction. Right-multiplying Eq.~\eqref{eq:rep} by $E$ gives $\widehat S_tE=C_t+B_tU_t\T E=C_t$ under the orthogonality assumption.
\end{proof}

For the same query $q_t$, projecting the pre-reduction readout onto $E$ gives $E\T\widehat y_t=C_t\T q_t=(S_tE)\T q_t=E\T y_t$ under the proposition's assumptions and $V\T E=0$. This equality holds for the unquantized recurrence of a single head driven by identical inputs in exact arithmetic. Calibration selects the readout directions preserved by this equality.

When a reduction discards a unit direction $d$ in the expanded coordinates, its state error is $J_t^{\mathrm{rank}}=Xdd\T V\T$. Hence $J_t^{\mathrm{rank}}E=0$ when $V\T E=0$. In the INT8 variants, rounding $C$ can change the shared projection directly, while rounding $B$ leaves it intact when $U_t\T E=0$. In a multilayer model, compression in one layer can also change the inputs to later layers.

\paragraph{Spectral update.}
For an expanded residual of width $r+1$, compute a unit minimum-eigenvalue direction of $X\T X$. Our decode kernel uses a Householder reflection \citep{householder} that maps this direction to the last coordinate up to sign. Taking the first $r$ columns of the reflection as $W$, we retain $(XW,VW)$. Any orthonormal basis of the same retained subspace gives the same matrix before packing, although rounding the coefficient columns separately can produce different stored matrices. Because $V$ has orthonormal columns, $XV\T$ has the nonzero singular values of $X$. The squared Frobenius loss before packing is $\lambda_{\min}(X\T X)$, the minimum achievable with residual rank $r$ and the current core held fixed \citep{eckart1936,brand2006}. At $r=8$ the eigensystem is $9\times9$.

\begin{figure}[htbp]
\centering\includegraphics[width=.88\linewidth]{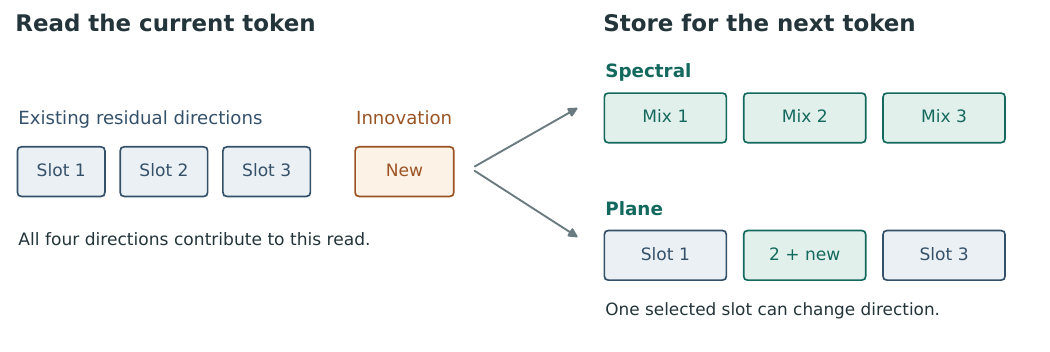}
\caption{Two ways to retain three adaptive directions after a write introduces a fourth. Spectral can mix all four directions into its retained subspace. In the illustrated Plane update, the incoming direction rotates slot 2. The shared value basis is present in both updates and omitted here.}
\label{fig:update}
\end{figure}

\paragraph{Plane update.}
Write $a_j$ for column $j$ of $A$ and $z=\beta\rho k$. For each $j$, consider a plane rotation \citep{givens} in the span of $U_j$ and $u$. The least loss incurred by retaining a single direction in that plane is the smaller eigenvalue of
\begin{equation}
 G_j=\begin{pmatrix}a_j\T a_j&a_j\T z\\ z\T a_j&z\T z\end{pmatrix}.
 \label{eq:plane}
\end{equation}
Choose the plane with the smallest loss. If $(h,s)$ is its unit leading eigenvector, store $hU_j+su$ and the paired coefficient $ha_j+sz$. The other $r-1$ basis columns retain their directions on this step. All coefficient columns have already received the delta update, and any basis column can be selected on a later token. This restriction makes Plane sensitive to basis orientation: replacing $(B,U)$ with $(BR,UR)$ for orthogonal $R$ preserves the incoming state but can change the candidate planes and the resulting loss. Figure~\ref{fig:update} illustrates the update. It uses $r$ analytic two-by-two problems, and the spectral minimum bounds its local squared loss from below. Our implementation reprojects the innovation, renormalizes the selected direction with a paired coefficient rescaling, and uses a deterministic index rule for numerically tied plane losses.

\paragraph{Coefficient quantization.}
We store $C$ and $B$ as signed INT8 coefficients with one FP32 scale per column, layer, head and request. Each updated column is rounded to the nearest representable code using its maximum absolute value, a symmetric scaling rule \citep{nagel,int8}. In the main comparisons, $E$ and $U$ stay in FP32. Future steps use the packed coefficients, so quantization error feeds back through the state. The error recurrence in Appendix~\ref{app:bound} accounts for both rank reduction and coefficient rounding.

\begin{algorithm}[Factorized decode for one head]
\label{alg:factorized-decode}
Take packed $C,B$ with their scales, bases $E,U$, and the current $k,v,q,\alpha,\beta$.
\begin{enumerate}
\setlength{\itemsep}{0pt}
\item Unpack $C,B$ and compute $C^+,X,V$ using Eq.~\eqref{eq:expand}.
\item $y\gets E(C^+)\T q+VX\T q$.
\item \textbf{If} $X$ has width $r$, set $(B',U')\gets(X,V)$. \textbf{Else} set $(B',U')\gets(XW,VW)$ for Spectral or rotate the selected pair from Eq.~\eqref{eq:plane} for Plane.
\item Store packed $C^+,B'$ with their scales and the basis $U'$. \textbf{Return} $y$.
\end{enumerate}
\end{algorithm}
Appendix~\ref{app:protocol} gives the numerical thresholds and safeguards used in implementation.

\par\medskip\noindent\begin{minipage}{\linewidth}
\textbf{Work per residual reduction.}
The costs below are per head after expansion to width $r+1$. Spectral uses $n_J$ FP64 Jacobi sweeps (up to 20 at rank eight) and applies the Householder reflection as a rank-one correction. Plane reuses $z\T z$ and rotates one column pair. The costs exclude recurrence updates, projections, readout, packing, data movement and numerical checks such as Spectral's $O(d_vr^2)$ check of $U\T U$ at each decode step (Appendix~\ref{app:protocol}).

\smallskip
{\centering\small\noindent
\begin{tabular}{@{}lcc@{}}
\toprule
Operation & Spectral & Plane \\
\midrule
Form Gram statistics & $O(d_kr^2)$ & $O(d_kr)$ \\
Select discarded direction & $O(n_Jr^3)$ & $O(r)$ \\
Transform retained factors & $O((d_k+d_v)r)$ & $O(d_k+d_v)$ \\
Maximum basis columns changed & $r$ & $1$ \\
\bottomrule
\end{tabular}\par}
\end{minipage}\par

\section{Evaluation}
\label{sec:evaluation}
We evaluate Qwen3.5-2B (18 recurrent layers and 16 state heads per layer) and Qwen3.5-4B (24 layers and 32 state heads per layer), both with $d_k=d_v=128$. Dense denotes the native model with FP32 recurrent matrices. Spectral and Plane use $c=13$ and $r=8$ with the same endpoint fit and integer coefficient format. We fit a separate basis on each checkpoint's native readouts. All main quality runs use FP32 model weights and greedy decoding.

On 2B, we compare with a DRRQR adaptation \citep{nazari2026state} that prunes query and key channels to $d_k=64$, preserves $d_v=128$, and uses recovery fine-tuning. Both DRRQR storage formats use the same recovered weights and FP32 recurrence. On a matched 2B RULER subset we also evaluate the official STEPQuant implementation at four and six bits \citep{yao2026stepquant}. On 4B, we compare Plane with the PACE-4 reference implementation \citep{pace}. Appendix~\ref{app:4b} describes the 4B calibration and PACE-4 schedule.

\paragraph{Benchmarks.}
We evaluate all 6,500 RULER 4K examples (500 per task) with official scoring \citep{hsieh2024ruler}. LongBench v1 \citep{bai2024longbench} contributes 3,750 examples across 14 English text tasks and two code tasks, with a 4K raw prompt budget. Both benchmarks average their task scores with equal weight. Appendix~\ref{app:protocol} gives the formatting, stopping, and scoring rules. For the full benchmarks, each checkpoint uses matched tokenized prompts and the same batch size across methods (eight for 2B and one for 4B). The full 2B Spectral RULER run uses a V100 and the other full-benchmark runs use A100 GPUs. The benchmark sets include development examples, and the basis fit uses FineWeb data.

\paragraph{Aggregate scores and individual outputs.}
On 2B, Plane changes the generated token sequence on 2,259 of 3,750 LongBench prompts (60.24\%) relative to Dense. Its macro score decreases by 0.062 percentage points. Task-level changes partly offset one another. Plane gains 3.37 points on 2WikiMultihopQA and loses 2.00 on PassageCount. On RULER, Spectral scores 0.09 points below Dense and Plane 0.26 points below (Table~\ref{tab:main}). Both lose 0.80 points on multi-value retrieval. On variable tracking, Dense scores 99.28, Spectral 98.64 and Plane 98.20.

Quantizing the recovered DRRQR state cuts its persistent storage by $3.76\times$ and lowers its macro scores by 0.057 points on RULER and 0.012 on LongBench. Spectral and Plane use 17.9\% less storage than DRRQR INT8 at batch eight and score 1.54 and 1.38 points higher on RULER, respectively. DRRQR INT8 scores 0.43 points higher than Plane on the full LongBench macro. The lead comes from LCC and RepoBench-P. Across the other 14 tasks, Plane averages 34.74 and DRRQR INT8 averages 33.75.

\par\medskip\noindent\begin{minipage}{\linewidth}
\centering\small
\captionsetup{hypcap=false}\captionof{table}{Quality and persistent recurrent storage. Panel A compares each method with Dense FP32 at the same checkpoint and batch size. We compute $\Delta$ (percentage points) before rounding the macro scores for display. SAMSum uses a raw few-shot prompt on 2B and Qwen's non-thinking chat template on 4B. \(\dagger\) PACE-4's packed storage estimate includes its decode buffer. Panel B uses the same ten prompts per RULER task and reports storage for one request, including shared tensors. The STEPQuant Hugging Face reference adapter runs at batch one and the other methods at batch eight.}
\label{tab:main}
\begin{tabular*}{\linewidth}{@{\extracolsep{\fill}}lrrrrrr@{}}
\toprule
\multicolumn{7}{@{}l}{\textbf{A. Full benchmarks}}\\
 & \multicolumn{2}{c}{RULER 4K, 6,500} & \multicolumn{2}{c}{LongBench 4K, 3,750} & \multicolumn{2}{c}{Persistent state}\\
\cmidrule(lr){2-3}\cmidrule(lr){4-5}\cmidrule(l){6-7}
Method & Score & $\Delta$ & Score & $\Delta$ & MiB & Compression\\
\midrule
\multicolumn{7}{@{}l}{\textbf{Qwen3.5-2B (batch 8)}}\\
Dense FP32 & 93.94 & --- & 34.925 & --- & 144.000 & $1.00\times$\\
DRRQR K64 FP32 & 92.36 & $-1.58$ & 35.303 & $+0.378$ & 72.000 & $2.00\times$\\
DRRQR K64 INT8 & 92.30 & $-1.64$ & 35.291 & $+0.366$ & 19.125 & $7.53\times$\\
Spectral INT8 & 93.85 & $-0.09$ & 34.823 & $-0.103$ & 15.700 & $\mathbf{9.17\times}$\\
Plane INT8 & 93.68 & $-0.26$ & 34.863 & $-0.062$ & 15.700 & $\mathbf{9.17\times}$\\
\midrule
\multicolumn{7}{@{}l}{\textbf{Qwen3.5-4B (batch 1)}}\\
Dense FP32 & 95.96 & --- & 38.438 & --- & 48.000 & $1.00\times$\\
Plane INT8 & 95.92 & $-0.04$ & 38.318 & $-0.120$ & 6.655 & $\mathbf{7.21\times}$\\
PACE-4\textsuperscript{\(\dagger\)} & 96.06 & $+0.10$ & 39.008 & $+0.569$ & 7.547 & $6.36\times$\\
\bottomrule
\end{tabular*}

\smallskip
\begin{tabular*}{\linewidth}{@{\extracolsep{\fill}}lrrrrr@{}}
\toprule
\multicolumn{6}{@{}l}{\textbf{B. Qwen3.5-2B on 130 matched RULER 4K prompts}}\\
 & & \multicolumn{3}{c}{Persistent state at B1 (MiB)} & \\
\cmidrule(lr){3-5}
Method & Score & Private & Shared & Total & Compression\\
\midrule
Dense FP32 & 92.92 & 18.000 & --- & 18.000 & $1.00\times$\\
STEPQuant @6 & 92.92 & 4.000 & 0.955 & 4.955 & $3.63\times$\\
STEPQuant @4 & 93.31 & 3.021 & 0.956 & 3.978 & $4.53\times$\\
Spectral INT8 & 93.36 & 1.886 & 0.609 & 2.496 & $7.21\times$\\
Plane INT8 & 93.21 & 1.886 & 0.609 & 2.496 & $7.21\times$\\
\bottomrule
\end{tabular*}
\end{minipage}\par\medskip

On 4B, Plane scores 0.04 points below Dense on RULER and 0.12 points below it on LongBench. PACE-4 leads Plane by 0.14 and 0.69 points, respectively. Relative to Dense, PACE-4 gains 7.50 points on TREC and averages 0.11 points higher across the other 15 LongBench tasks. On SAMSum, Plane scores 37.67 ROUGE-L against 37.89 for Dense under the same non-thinking prompt (Appendix~\ref{app:4b}).

\paragraph{Persistent-state memory accounting.}
For batch size $N$, $L$ recurrent layers, $H$ heads and sharing groups of $g$ layers, the INT8 representation occupies the following number of bytes:
\begin{equation}
 M(N)=NLH\big[\underbrace{d_k(c+r)}_{C,B}+\underbrace{4d_vr}_{U}
       +\underbrace{4(c+r)}_{\text{scales}}\big]
       +\underbrace{4(L/g)Hd_vc}_{E}.
 \label{eq:memory}
\end{equation}
The dense reference is $4NLHd_kd_v$. On 2B at batch eight, factorization alone reduces persistent storage from 144.00 to 33.23\,MiB in FP32 ($4.33\times$). Packing $C$ and $B$ into INT8 brings the footprint to 15.70\,MiB, another $2.12\times$ reduction and $9.17\times$ overall. The packed representation uses 638,976 bytes once per model for the shared bases and 1,977,984 bytes per request for private factors and scales. Per-request storage is therefore $1.8864+0.609375/N$\,MiB. As the fixed cost is amortized, compression relative to dense rises from $7.21\times$ at batch one to $9.17\times$ at batch eight and $9.49\times$ at batch 64 (Fig.~\ref{fig:batch-scaling}). Including bases and scales, this amounts to 4.44, 3.49 and 3.37 bits per element of the original dense state at those batch sizes, respectively.

DRRQR INT8 uses 2.390625\,MiB of codes and scales per request, giving a constant $7.53\times$ compression ratio from the tensor byte count. At batch one the byte counts give a slight advantage to DRRQR INT8 (2.391 versus 2.496\,MiB). At batch eight the shared representation uses 17.9\% less storage. At batch 64 this gap grows to 20.7\%, based on 121.34\,MiB measured for Plane INT8 and 153.00\,MiB calculated from the DRRQR INT8 tensor shapes.

Including resident recurrent runtime buffers and diagnostics increases batch-eight usage to 19.29\,MiB for Plane and 18.58\,MiB for Spectral, compared with 145.13\,MiB for dense. Spectral also has transient coefficient conversion with a separate 5.50\,MiB upper bound. Model weights, convolution histories, attention caches and prefill activations lie outside these counts. A native layer can hold a dense terminal state during its conversion, so Eq.~\eqref{eq:memory} describes storage between updates. Table~\ref{tab:factor-precision} compares this format with FP32 coefficients and a quantized shared basis.

On 4B at batch one, Plane's measured recurrent allocation reaches 7.611\,MiB when workspaces and diagnostics are included. The PACE-4 reference simulates quantization on floating-point states. Its packed-format estimate includes 6.375\,MiB of codes and scales and 1.172\,MiB for the decode buffer. Measuring resident GPU memory and serving latency for PACE-4 would require a packed backend.

\subsection{Comparison with full-state quantization}
We evaluate STEPQuant \citep{yao2026stepquant} at nominal four- and six-bit budgets using the authors' \href{https://github.com/Dreamer-Toby/STEPQuant/blob/6ad6c78fdf968252fd6bd05bd4b5c72d7b805f02/stepquant/adapters.py}{Hugging Face reference adapter}. It accepts one unpadded request at a time and evaluates the prefill recurrence token by token. To limit evaluation cost, we use the first ten validation prompts from each of the 13 RULER tasks.

Both settings use the same calibration statistics from the \href{https://huggingface.co/datasets/Salesforce/wikitext/tree/b08601e04326c79dfdd32d625aee71d232d685c3}{WikiText-2 raw training split} \citep{wikitext}. The official sampler joins the rows with blank lines, tokenizes the resulting text without special tokens and draws 32 contiguous 2,048-token windows with replacement using uniformly sampled start positions and seed zero. STEPQuant uses its packed-state codec during decode. We select dense, Spectral and Plane answers from the batch-eight runs by matching all 130 input token sequences, using the same checkpoint, greedy decoding and 128-token output cap. Panel B of Table~\ref{tab:main} counts the official codec tensors, including pivots, scales and shared tables, and derives the dense and factorized footprints from their tensor shapes.

The two factorized representations use 37\% fewer bytes than STEPQuant @4 under this accounting. Much of the difference comes from representing only 21 value coordinates per head. STEPQuant retains the full state shape and assigns different precision to its components. Counting only private bytes would yield a $5.96\times$ ratio for @4 and $4.50\times$ for @6. Scores on this subset differ on a few examples. Its size and the batch/backend difference preclude a reliable ranking of the four compression settings by quality. The authors benchmark serving throughput with a separate \href{https://github.com/Dreamer-Toby/STEPQuant/blob/6ad6c78fdf968252fd6bd05bd4b5c72d7b805f02/REPRODUCTION.md}{batched SGLang backend}.

\subsection{Basis sharing under a storage budget}
\label{sec:ablation}
We carried forward $c=13$ and $r=8$ from a 2B development study with a 48\,MiB batch-eight recurrent-storage cap, including convolution histories and static recurrent tensors. The development screen used 16 examples from each of the 13 RULER tasks. Follow-up rank comparisons used four of those 16 per task. All 208 distinct prompts reappear in the final 6,500-example evaluation. We retained the same ranks on 4B. Three-layer sharing groups follow the recurrent blocks between attention layers in both checkpoints.

We match the persistent recurrent storage of four compressed FP32 representations at batch one. Each uses 4,915,200 bytes including its shared basis when present. The fixed-only control uses 25 shared directions. The adaptive-only control uses rank 17 in the first 12 recurrent layers and rank 16 in the last six to meet the same budget. Spectral and Plane combine 13 shared directions with eight adaptive directions. We evaluate all five conditions, including Dense, on the same 6,500 RULER 4K and 3,750 LongBench 4K prompts at batch eight on one A100. The representations use different update implementations and can have different workspace requirements.

\begin{table}[htbp]
\centering\small
\caption{Full-benchmark FP32 ablation with equal persistent recurrent storage at B1 for the four compressed conditions. Storage includes shared bases. Quality is measured at B8 on A100, with full-SVD endpoint initialization for the adaptive variants. The Spectral row uses the FP32 update whose residual basis drifts during decoding (Appendix~\ref{app:spectral-numerics}).}
\label{tab:equal}
\begin{tabular}{@{}lrrrr@{}}
\toprule
Representation & B1 MiB & B8 MiB & RULER 4K & LongBench 4K\\
\midrule
Dense & 18.0000 & 144.00 & 93.94 & 34.925\\
Fixed only, $c=25$ & 4.6875 & 29.30 & 50.42 & 19.023\\
Adaptive only, $r=16/17$ & 4.6875 & 37.50 & 94.16 & 34.833\\
Shared + residual, Spectral & 4.6875 & 33.23 & 93.88 & 34.840\\
Shared + residual, Plane & 4.6875 & 33.23 & 93.70 & 34.818\\
\bottomrule
\end{tabular}
\end{table}

At this storage budget, Spectral and Plane gain 43.46 and 43.28 RULER points over the fixed-only control and about 15.8 points each on LongBench (Table~\ref{tab:equal}). The fixed-only readout uses the entire current write, including its component outside $E$ (Appendix~\ref{app:protocol}). The adaptive variants can retain those components from the prompt endpoint and across decode steps. The scores reflect both effects at the respective rank allocations. The adaptive-only control leads RULER by 0.28 points over Spectral and 0.46 over Plane. The LongBench scores of these three adaptive variants are within 0.022 points of one another. For this FP32 Spectral control, the largest entrywise magnitude of $E\T U$ at the final decode boundary exceeded $5\times10^{-5}$ in 1,107 of 1,289 batches (85.9\%). Its scores describe this FP32 implementation. In a replay of the batch with the largest final overlap, the peak on requests still generating was $1.05\times10^{-4}$ and the near-unit overlap occurred after the corresponding request had ended (Appendix~\ref{app:spectral-numerics}).

\begin{figure}[htbp]
\centering
\includegraphics[width=.96\linewidth]{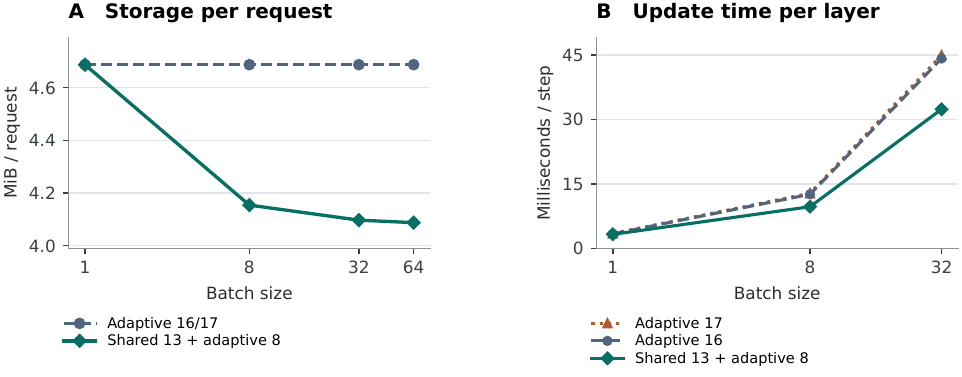}
\caption{Sharing reduces per-request storage and narrows the adaptive update. Left: persistent memory per request, amortizing the shared basis over the batch. Right: time for one FP32 recurrent-layer update on an A100, using a common QR/SVD backend. The adaptive-only timing controls have uniform ranks 16 and 17, which bracket the ranks of the mixed memory control.}
\label{fig:sharing}
\end{figure}

Sharing reduces the private adaptive rank from 16--17 directions to eight. The adaptive-only control requires 4.6875\,MiB per request. The shared FP32 factorization requires 4.078125\,MiB per request plus 0.609375\,MiB once, using 11.4\% less storage than the adaptive-only control at batch eight. At batch 64, this gives 261.61 versus 300.00\,MiB (Fig.~\ref{fig:sharing}).

A shared basis also reserves directions independently of their instantaneous energy. In a constructed stream with weak signal in the common subspace and a stronger orthogonal residual, Spectral preserves the final common projection to relative error $2.8\times10^{-5}$. Fully adaptive ranks 17 and 21 incur errors of 0.987 and 0.983 on that projection and achieve smaller global Frobenius errors. On isotropic inputs, the relative readout errors are 0.790 for the shared representation and 0.703 and 0.649 for the two fully adaptive controls. The readout benefit of sharing depends on how future inputs align with the calibrated subspace.

\paragraph{Reading a question after compression.}
Native prefill predicts the first answer token before recurrent compression. We test later access on all 4,000 validation prompts from the eight RULER 4K needle-in-a-haystack tasks. In the split schedule, we prefill the context, optionally compress its terminal recurrent states, and process the remaining 38--106 question tokens through cached decoding before selecting the first answer token. At batch one, both dense schedules generate identical answers and score 99.875. Plane INT8 scores 99.563 and Spectral INT8 scores 99.575. Most of the drop comes from multi-value retrieval, where the score falls from 99.60 to 96.95 for Plane and 97.00 for Spectral. Attention layers keep their ordinary caches, so the scores describe retrieval by the full hybrid model.

\subsection{End-to-end latency and decode throughput}
We time the complete model in eager execution on one NVIDIA A100 PCIe 40\,GB with BF16 weights, separately from the FP32 quality experiments. Both conditions run in PyTorch \citep{pytorch}. We implement the compact Plane update in Triton \citep{triton}. Table~\ref{tab:timing} reports medians of three matched host-time measurements at each shape. Each request includes native prefill, endpoint conversion when applicable, a first cached step, 16 warmup decode steps and 128 timed decode steps. The first and warmup steps count towards the request total. We report prefill, steady decode and actual request latency separately.

\begin{table}[htbp]
\centering\small
\caption{Full-model latency in seconds. Each pair is dense / Plane INT8. Decode covers 128 steps, and the request total includes all 145 cached steps. Each column is a separate median.}
\label{tab:timing}
\begin{tabular}{@{}rrrrr@{}}
\toprule
Batch & Prompt tokens & Prefill incl.\ packing & Decode 128 & Whole request\\
\midrule
1 & 128  & 0.201 / 0.262 & 6.852 / 7.117 & 7.989 / 8.345\\
1 & 4096 & 1.026 / 1.101 & 6.663 / 7.144 & 8.626 / 9.214\\
8 & 128  & 0.213 / 0.281 & 6.836 / 7.203 & 7.986 / 8.453\\
8 & 4096 & 1.859 / 1.899 & 6.695 / 7.212 & 9.452 / 10.089\\
\bottomrule
\end{tabular}
\end{table}

Plane takes 4.5--6.8\% longer per complete request in these configurations. At batch eight and 4K, endpoint packing and prefill together add 0.040\,s relative to dense, while the measured 128-step decode adds 0.517\,s. This locates most of the overhead after the prompt. In an operator-level comparison, shrinking the adaptive rank reduces the time of a single recurrent layer on a common backend (Fig.~\ref{fig:sharing}). That comparison holds the factorized update implementation fixed. The native dense kernel has a different execution path. The operator result therefore explains a benefit within the low-rank family, while the complete request measurement determines the observed latency relative to dense.

\begin{figure}[!htb]
\centering
\includegraphics[width=.96\linewidth]{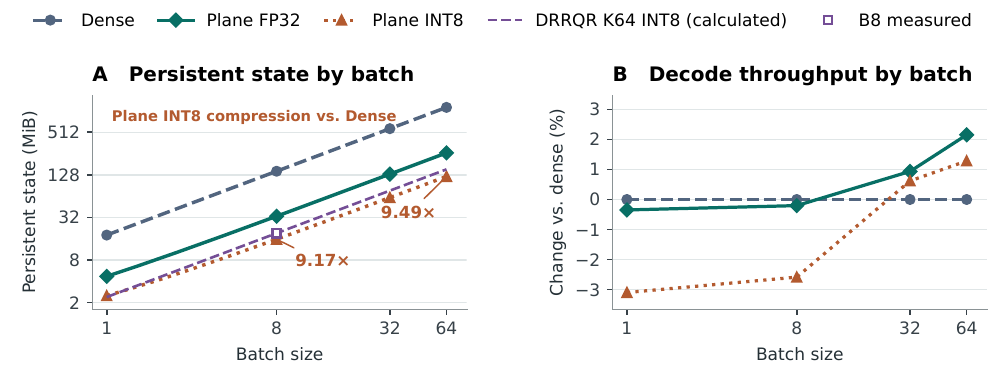}
\caption{Batch scaling on Qwen3.5-2B. The left panel shows measured persistent recurrent storage (markers) and values calculated from tensor shapes (lines), including shared bases and scales. DRRQR INT8 was measured at batch eight. Labels give Plane INT8 compression relative to dense. The right panel shows median full-model CUDA Graph decode throughput for the Plane variants relative to dense, with 128-token prompts and FP32 weights.}
\label{fig:batch-scaling}
\end{figure}

\paragraph{Batch scaling with CUDA Graphs.}
In a separate experiment, we use FP32 model weights, 128-token prompts and CUDA Graph replay for dense and both Plane storage formats. We measure three matched repeats at each batch size (1, 8, 32 and 64) in one session on an NVIDIA A100 PCIe 40\,GB. Each throughput ratio uses dense measured at the same batch size (Fig.~\ref{fig:batch-scaling}).

At batch 64, median decode throughput is 2.2\% above Dense for Plane FP32 and 1.3\% above Dense for Plane INT8. Across the three paired repeats, the INT8 differences range from $+1.20\%$ to $+1.35\%$. These runs show near-dense decode throughput on this workload.

With a fresh graph per repeat, request time falls by 9.7\% for FP32 and 8.5\% for INT8 (Table~\ref{tab:graph-timing}). Shorter graph preparation and capture account for most of the difference. Removing that phase gives medians of 6.397\,s (dense), 6.359\,s (Plane FP32) and 6.423\,s (Plane INT8).

\begin{table}[!htb]
\centering\small
\caption{CUDA Graph timing and recurrent memory at batch 64 with 128-token prompts. Times are medians of three matched repeats. Request time includes prefill, state packing, decoder setup, graph capture and 145 cached steps. Memory ratios are relative to dense. The upper bound with buffers adds recurrent workspaces, graph inputs and the allocated graph-pool increment to persistent state.}
\label{tab:graph-timing}
\setlength{\tabcolsep}{3.8pt}
\begin{tabular}{@{}lrrrrrrr@{}}
\toprule
 & \multicolumn{4}{c}{Host time (s)} & & \multicolumn{2}{c}{Recurrent memory (GiB)}\\
\cmidrule(lr){2-5}\cmidrule(l){7-8}
Method & Prefill + pack & Graph setup & Decode 128 & Request & Tokens/s & Persistent & With buffers\\
\midrule
Dense & 1.907 & 1.424 & 3.875 & 7.821 & 2,114 & 1.125 ($1.00\times$) & 1.193 ($1.00\times$)\\
Plane FP32 & 2.005 & 0.667 & 3.793 & 7.060 & 2,160 & 0.255 ($4.40\times$) & 0.346 ($3.45\times$)\\
Plane INT8 & 1.992 & 0.739 & 3.826 & 7.153 & 2,141 & 0.118 ($\mathbf{9.49\times}$) & 0.209 ($\mathbf{5.72\times}$)\\
\bottomrule
\end{tabular}
\end{table}

\section{Discussion}
The fixed span gives calibrated readout directions priority during residual reduction. This preserves a weak signal aligned with the span in the directed test, while the fully adaptive controls achieve lower readout errors on isotropic inputs. In the equal-budget FP32 study, the adaptive-only control scores slightly higher on RULER than the shared variants. Sharing uses fewer request-specific directions and amortizes the basis as the number of requests grows.

Both updates read the current token's output before reducing the residual. With the core fixed, Spectral minimizes the Frobenius error of the expanded residual before coefficient quantization. Plane searches a smaller set of rotations and can discard more state energy. The effect on a later readout depends on how subsequent recurrent updates transform the discarded component and how strongly the query reads it (Appendix~\ref{app:bound}).

Close aggregate scores can coexist with frequent changes in individual generations. The full-prompt setup predicts the first answer token during native prefill. In the cached-question test, the compressed recurrence processes the question before that prediction. The first token differs from Dense on 1,107 of 4,000 prompts for Plane and 478 for Spectral, while both retrieval scores stay within 0.32 points of Dense. These evaluations support a claim about aggregate benchmark quality.

At batch 64 on Qwen3.5-2B, including workspaces and graph buffers gives Plane INT8 a $5.72\times$ reduction in the recurrent memory upper bound relative to Dense FP32. Eager whole-request latency increases by 4.5--6.8\% in the measured small-batch regimes.

\subsection{Limitations}
The evaluations cover two Qwen3.5 checkpoints, 4K prompt budgets, and predominantly short outputs. The full RULER evaluation includes all 208 prompts used in the initial screen and subsequent rank comparisons (3.2\% of the benchmark). Rescoring the same 2B outputs on the remaining 484 prompts per task (6,292 total) gives 93.96 for Dense, 93.87 for Spectral INT8 and 93.71 for Plane INT8. The gaps to Dense are similar after excluding these screens. We fit the bases themselves on separate FineWeb documents for each checkpoint. Longer free-running generations and other calibration domains remain open. At the end of decoding, basis overlap in the FP32 equal-memory Spectral control exceeded the threshold in 85.9\% of batches. The batch maxima include requests that had already finished. We measured the contribution to active states separately for the GovReport batch with the largest final overlap. Leakage on the other batches and the effect of the safeguards on free-running FP32 quality remain unmeasured (Appendix~\ref{app:spectral-numerics}).

The recovered DRRQR and PACE-4 quality comparisons cover the full benchmarks. STEPQuant covers 130 RULER prompts. Small differences in aggregate scores are descriptive and do not establish a quality ranking across methods. PACE-4 uses a reference simulator and an estimated packed footprint. Serving comparisons with these baselines would require matched measurements. The large-batch CUDA Graph study uses short prompts and includes fresh graph setup in request latency. Total device memory also includes model weights, attention caches, and prefill activations.

\section{Conclusion}
A calibrated value basis and a request-specific residual give complementary roles to fixed and adaptive directions. The projected recurrence explains when residual truncation preserves the shared component, and the rank-one write gives two online reductions for maintaining the residual. With quantized coefficients and fixed model weights, the representation yields $9.17\times$ recurrent-state compression on Qwen3.5-2B at batch eight and $7.21\times$ on Qwen3.5-4B at batch one, with aggregate RULER and LongBench scores close to Dense. At batch 64 on Qwen3.5-2B, Plane INT8 reduced persistent recurrent-state storage by $9.49\times$. With 128-token prompts on one A100, CUDA Graph replay delivered 2,141 decode tokens/s for Plane and 2,114 for Dense.

\par
{\footnotesize\setlength{\bibsep}{2.25pt}\bibliographystyle{abbrvnat}
\bibliography{references}}
\appendix
\section{Local approximation and propagation}
\label{app:bound}
In exact arithmetic under the basis assumptions in Eq.~\eqref{eq:rep}, the expanded value basis $V$ in Eq.~\eqref{eq:expand} is orthonormal and $E\T V=0$. If $X=P\Sigma W\T$, then $XV\T=P\Sigma(VW)\T$ has the same nonzero singular values as $X$. The Eckart--Young theorem gives the spectral loss in Section~\ref{sec:method}, even when $X$ is rank deficient. In a plane update the discarded coordinate has coefficient $-s a_j+h z$. Minimizing its squared norm over $h^2+s^2=1$ gives the smaller eigenvalue of $G_j$. Leaving every other residual coordinate in place preserves orthogonality. A joint spectral update can always choose the discarded plane direction, which proves the lower bound on Plane's loss.

To see how the local loss enters a later read, use identical $k_t,v_t,q_t,\alpha_t,\beta_t$ in a dense and a compressed recurrence. Let $F_t(S)$ denote the state update in Eq.~\eqref{eq:update} and let $D_t=S_t-\widehat S_t$. Evaluate the pre-storage update and readout in exact arithmetic, with storage error $J_t=F_t(\widehat S_{t-1})-\widehat S_t$ relative to the full write. Then
\begin{align}
 D_t &= A_tD_{t-1}+J_t, &
 A_t &= \alpha_t(I-\beta_t k_t k_t\T),\\
 y_t-\widehat y_t &= (A_t D_{t-1})\T q_t. &&\label{eq:read-error}
\end{align}
For $\|k_t\|_2\leq1$, $0\leq\beta_t\leq1$, and $0\leq\alpha_t\leq1$, $\|A_t\|_2\leq\alpha_t$. Iteration gives
\begin{equation}
 \|D_t\|\F \leq
 \Big(\prod_{j=1}^{t}\alpha_j\Big)\|D_0\|\F+
 \sum_{i=1}^{t}\Big(\prod_{j=i+1}^{t}\alpha_j\Big)\|J_i\|\F .
\end{equation}
Equation~\eqref{eq:read-error} gives the ideal readout in exact arithmetic, including arbitrarily small innovations. Both main kernels compute the current readout from the full residual write. They apply the relative innovation cutoff only when forming the state to store (Appendix~\ref{app:protocol}). The omitted component therefore enters $J_t$, along with rank reduction and coefficient rounding, and can affect later reads. Ordinary floating-point rounding can also perturb the current readout. The endpoint fit determines $D_0$. Integer rounding can perturb $C$ even within the common span. In a multilayer model an earlier layer can change later queries, keys and gates, and different generated tokens can change every subsequent input. The bound concerns one head driven by prescribed inputs.

\section{Evaluation and implementation details}
\label{app:protocol}
\paragraph{Calibration inputs and checkpoints.}
For \href{https://huggingface.co/Qwen/Qwen3.5-2B}{Qwen3.5-2B}, we used the \texttt{sample-10BT} training split of \href{https://huggingface.co/datasets/HuggingFaceFW/fineweb/tree/46f83202396a215f2d3b7ba6ab347e5e8d031e87}{FineWeb}. We shuffled the stream with seed 43 and a 10,000-document buffer. From a pool of 128 eligible documents we excluded 32 used in an earlier pilot, then took the first 16 remaining documents in pool order and retained the first 2,048 tokens of each. For \href{https://huggingface.co/Qwen/Qwen3.5-4B}{Qwen3.5-4B}, we scanned a local extract of the \texttt{sample-10BT} training split of \href{https://huggingface.co/datasets/HuggingFaceFW/fineweb-edu/tree/87f09149ef4734204d70ed1d046ddc9ca3f2b8f9}{FineWeb-Edu} in stored order. We kept the first 16 distinct prefixes that reached 2,048 tokens under the 4B tokenizer without special tokens. All 16 prefixes match the corresponding documents in the linked public revision. The model checkpoint revisions were not recorded.

\paragraph{Endpoint fit.}
The randomized FP32 endpoint fit uses a Gaussian sketch $\Omega\in\R^{128\times16}$ with seed 20261102 and eight oversampling columns for rank eight. It starts with $Q_0=\operatorname{orth}(R\T\Omega)$ and performs three power iterations $Q_{j+1}=\operatorname{orth}(R\T(R Q_j))$. For $Z=RQ_3$, it extracts the leading eight eigenvectors of the symmetrized $Z\T Z$ and maps them back with $Q_3$. Both the sketch orthogonalization and the final orthogonalization against $E$ use two-pass modified Gram--Schmidt \citep{mgs}. A projected column below the numerical rank threshold is replaced by the coordinate vector with the largest projected norm, orthogonalized against the current basis and, for the final factor, against $E$. The threshold is $8\epsilon_{\mathrm{FP32}}$ times the largest input column norm, where $\epsilon_{\mathrm{FP32}}=2^{-23}$. The final coefficients are refitted against the original terminal residual with the repaired directions.

\paragraph{Decode safeguards.}
Both main INT8 updates read the full residual write $\delta=\beta[(I-EE\T)v-\alpha U B\T k]$ using the incoming $B,U$. For storage, they start with $\eta=\delta-U(U\T\delta)$ and twice remove its projections onto $E$ and then $U$, in that order. They omit the new direction if $\|\eta\|_2\leq 32\epsilon_{\mathrm{FP32}}\|\delta\|_2$.

Spectral scales the Gram matrix by its largest absolute entry for the FP64 Jacobi solve. After each cached update, it checks the orthogonality of the retained basis for each head and request using $e_U=\max_{ij}|(U\T U-I_r)_{ij}|$ with a tolerance of $5\times10^{-5}$. Appendix~\ref{app:spectral-numerics} reports the overlap $E\T U$ between the shared and adaptive bases.

Plane rescales coefficient pairs before comparing losses, breaks numerical ties by lowest index and selects the first column when $B=0$. It normalizes the rotated direction and multiplies its coefficient by the original norm. Spectral unpacks $C,B$ into FP32 before the update and repacks them afterward. Plane handles conversion inside its kernels. Both encode each column $x$ with FP32 scale $\sigma=\max_i|x_i|/127$ (set to one if zero) and codes $\operatorname{clip}_{[-127,127]}(\operatorname{round}_{\rm even}(x_i/\sigma))$. Dequantization multiplies each code by $\sigma$.

\paragraph{Decoding and scoring.}
The full RULER run uses the 4K validation data in source order, all 500 examples per task, greedy generation and a cap of 128 new tokens. All RULER results use the \href{https://github.com/NVIDIA/RULER/blob/main/scripts/eval/synthetic/constants.py}{official case-insensitive substring rules} \citep{hsieh2024ruler}. For the two QA tasks, a response earns one point if it contains any complete reference answer and zero otherwise. For each other task, it earns the fraction of reference strings it contains. On both benchmarks we average the sample scores within each task and round the resulting percentages to two decimal places. We average these task percentages with equal weights.

The main LongBench scores use the v1 task templates. For raw prompts longer than 4,096 tokens we decode the first and last 2,048 tokens, then format and tokenize the resulting text. TREC, TriviaQA, LCC and RepoBench-P use unwrapped prompts on both checkpoints. SAMSum uses an unwrapped prompt on 2B and Qwen's non-thinking chat template on 4B. The remaining tasks use the non-thinking wrapper on both checkpoints. The raw budget precedes the wrapper, which can add tokens. We use the benchmark's task-specific generation caps of 32--512 tokens. Metrics include QA F1, ROUGE-L \citep{rouge}, classification, retrieval and counting scores and code edit similarity as appropriate. Table~\ref{tab:tasks} reports the component scores.

The single-document and multi-hop reading tasks include NarrativeQA, Qasper, HotpotQA, 2WikiMultihopQA and MuSiQue \citep{narrative,qasper,hotpot,twoWiki,musique}. GovReport, QMSum and Multi-News supply document and meeting summarization tasks \citep{govreport,qmsum,multinews}. The few-shot tasks use TREC question classification, TriviaQA and SAMSum \citep{trec,trivia,samsum}. The code tasks use LCC and RepoBench-P \citep{longcoder,repobench}. We use the LongBench versions of these datasets and its own MultiFieldQA-en, PassageCount and PassageRetrieval-en tasks \citep{bai2024longbench}.

The main quality runs use PyTorch 2.5.1 with CUDA 12.1, Transformers 5.9.0, and Triton 3.1.0 for the custom kernels. The 2B quality runs use the FP32 PyTorch delta-rule implementation for native prefill.

\paragraph{DRRQR recovery.}
We select 64 key coordinates per recurrent head with joint Q/K rank-revealing QR \citep{nazari2026state}. Calibration uses 128 document prefixes of 2,048 tokens from the same FineWeb training split, with streaming shuffle seed 42 and buffer size 10,000. It uniformly samples 2,500 query and 2,500 key vectors per key head after convolution and before $\ell_2$ normalization. Pivoted QR is followed by up to 20 swaps with a strong-RRQR tolerance of 1.5. Recovery uses 32,000 FineWeb sequences of 2,048 tokens \citep{penedo2024fineweb} and 2,000 optimizer updates at effective batch size 16. The objective adds next-token cross-entropy and $T^2 D_{\rm KL}(p_{\rm teacher}^{(T)}\|p_{\rm student}^{(T)})$ with equal weights, where $T=2$ and the original model supplies the teacher logits at all input positions. We train rank-32 Q/K/V LoRA adapters with scale $\alpha=64$, the Gated DeltaNet convolutions and norms, the norms of the recurrent decoder blocks, and the final text-model norm. The full-attention blocks stay frozen. We use AdamW with $\beta_1=0.9$, $\beta_2=0.95$, $\epsilon=10^{-15}$, weight decay 0.1 and gradient norm clipping at 1. The learning rate warms up linearly to $10^{-4}$ over 100 updates and decays to $10^{-5}$ on a cosine schedule. We merge the recovered weights and evaluate with the FP32 PyTorch recurrence on one A100 at batch eight.

\paragraph{DRRQR INT8 storage.}
Both DRRQR variants use the same recovered weights, tokenized inputs, and batches of eight on the same A100. We pack each layer's $64\times128$ terminal state after FP32 prefill. A signed INT8 code stores each entry. Each value column has an FP32 scale equal to its maximum absolute entry divided by 127, with a unit scale for an all-zero column. We round the scaled entries to the nearest code in $[-127,127]$. Each cached decode step dequantizes the incoming state, computes the update and readout in FP32, then requantizes the updated state for the next step. This uses $NLH(64\cdot128+4\cdot128)$ persistent bytes, comprising 18.00\,MiB of codes and 1.125\,MiB of scales at batch eight. The first answer token comes from FP32 prefill and matches between the two DRRQR variants on all evaluated prompts.

\paragraph{Floating-point variation.}
On 2B at batch size eight, Dense, Spectral and Plane give the same first token on all 3,750 LongBench examples. We also compared batch sizes one and eight for up to 16 generated tokens. At each step we compared logits for 256 fixed vocabulary entries and the greedy token, using the tolerance $|\ell_1-\ell_8|\le 2\times10^{-4}(1+|\ell_8|)$. Eight comparisons per factorized method exceeded this tolerance despite identical generated tokens and scores. We observed the same pattern in the equal-memory and factor-precision ablations. Controlled replays using identical captured operands for the endpoint fit, packing and the first Plane update agree across batch placements on the tested device. In one natural input, a small change in the native endpoint shifted a scaled coefficient from $-8.4992$ to $-8.5002$, crossing an INT8 rounding boundary. This explains how small batch-dependent differences can enter the compact state. It does not identify the source of every later logit difference.

\paragraph{Cached-question protocol.}
All four conditions run at batch one with FP32 model weights on one A100. The split conditions reuse the full prompt's token IDs, with a context prefix processed by native prefill and a question suffix processed by cached decoding. Relative to split dense, the first answer token differs on 1,107 of 4,000 prompts for Plane and 478 for Spectral. The logit probes exceed the numerical tolerance for both compressed variants on all prompts. After a token diverges, later logits reflect different token histories. We score all 4,000 prompts under each condition.

\paragraph{Ablation controls.}
The equal-memory experiment uses a full FP32 SVD of the terminal residual for all adaptive variants. The fixed-only control initializes $C=S_TE$ by direct projection and stores only $C$ per request. On every decode step it updates $C$ by Eq.~\eqref{eq:expand} and reads
\[
 y_t=E(C_t^+)\T q_t+\beta_t(k_t\T q_t)(I-EE\T)v_t .
\]
The second term recovers the current write outside the common span for this read. Later steps have access only to the retained coefficients. The adaptive-only control uses rank 17 in the first 12 recurrent layers and 16 in the last six. It reads from the factors augmented by the current write, then applies reduced FP32 QR decompositions to both rank-$(r+1)$ factors and truncates the SVD of the resulting small matrix to rank $r$. For Plane, the largest recorded absolute entry of $U\T U-I$ is $2.41\times10^{-5}$. The isolated timing experiment in Fig.~\ref{fig:sharing} uses a common FP32 QR/SVD backend, matched inputs, 16 heads of dimension 128, and three measured repeats per shape. Initialization is outside this operator timing and inside the full-model request measurements.

\paragraph{Protection under competing writes.}
Both synthetic streams run for 32 steps on 16 heads of dimension 128 with $\alpha=\exp(-0.01)$ and $\beta=0.2$. They use the same calibrated basis and FP32 QR/SVD truncation across methods. In the directed stream, let $e_i$ denote the columns of $E$ and $f_j$ an orthonormal basis of its complement. The initial symmetric state has eigenvalue 0.03 along each $e_i$ and eigenvalues decreasing linearly from 3 to 1 along the $f_j$. At step $t=0,\ldots,31$ the query is $e_0$, the key is $f_t$, and the value is $0.02e_{t\bmod 13}+2f_{t+1}$, with indices starting at zero. The isotropic stream draws the initial entries independently from $\mathcal{N}(0,0.1^2)$ and the query, key, and value entries independently from $\mathcal{N}(0,1)$ at each step, using seed 222. It normalizes each key to unit length. Both streams apply the usual $1/\sqrt{128}$ query scaling. At the final step we measure the relative error in the common projection $\|(\widehat S_{32}-S_{32})E\|\F/\|S_{32}E\|\F$ for the directed stream and the relative readout error $\|\widehat y_{32}-y_{32}\|\F/\|y_{32}\|\F$ for the isotropic stream. Both references are FP64 dense trajectories aggregated over heads.

\paragraph{Coefficient and basis precision.}
We vary only the factor storage policy for Spectral, with 13 shared and eight adaptive directions. All three conditions use FP32 model weights, the same randomized endpoint fit algorithm, and batch eight on one A100. The main Spectral INT8 RULER score in Table~\ref{tab:main} was measured separately on a V100. For LongBench, the main INT8 Spectral and the INT8 $C,B$ precision condition have identical generated token sequences and scores on all 3,750 inputs. The residual basis $U$ stays in FP32. For INT8 $E$, we store the codes, column scales and an FP32 triangular correction derived from a QR factorization of the dequantized basis. Endpoint fitting and decoding use the reconstructed basis. The table counts the scales and correction in persistent storage.

\begin{table}[!htb]
\centering\small
\caption{Spectral factor precision on the full RULER and LongBench 4K cohorts. All scores use batch eight on A100 with the randomized endpoint fit. Memory refers to the persistent recurrent representation, including bases, scales and the basis correction when used.}
\label{tab:factor-precision}
\begin{tabular}{@{}lrrrr@{}}
\toprule
Storage format & RULER & LongBench & B1 MiB & B8 MiB\\
\midrule
FP32 & 93.86 & 34.851 & 4.688 & 33.234\\
INT8 $C,B$ & 93.83 & 34.823 & 2.496 & 15.700\\
INT8 $C,B,E$ & 93.81 & 34.813 & 2.105 & 15.310\\
\bottomrule
\end{tabular}
\end{table}

Quantizing $C,B$ accounts for most of the savings (Table~\ref{tab:factor-precision}). Encoding $E$ as well reduces storage by a further 15.6\% at batch one and 2.5\% at batch eight, yielding $8.55\times$ and $9.41\times$ compression relative to dense FP32. Both macro scores change by at most 0.05 points from FP32 to the most compact setting.

\paragraph{Physical storage.}
At batch eight the compressed representation comprises 3,833,856 bytes for $C$, 2,359,296 for $B$, 9,437,184 for $U$, 638,976 for $E$, and 193,536 for coefficient scales. STEPQuant @4 at batch one uses 3,168,256 bytes of packed state, pivots and scales, plus 1,002,672 bytes of shared codec tensors. For @6 the corresponding counts are 4,194,304 and 1,001,472 bytes. One MiB is $2^{20}$ bytes.

\subsection{Spectral orthogonality in FP32 and INT8}
\label{app:spectral-numerics}
The FP32 equal-memory Spectral control uses terminal SVD initialization and a fused decode update. The main Spectral INT8 evaluation uses the randomized endpoint fit, explicit common-space reprojection, a relative innovation cutoff and Gram scaling. In the FP32 control, the maximum absolute entry of $E\T U$ at the final decode boundary exceeded $5\times10^{-5}$ in 1,107 of 1,289 batches. The largest final overlap (0.9862) occurred in a batch of eight GovReport examples after 511 cached updates, up from $1.49\times10^{-7}$ at the end of prefill. In the main Spectral INT8 evaluation, the largest final overlap is $4.59\times10^{-7}$ on RULER and $8.95\times10^{-7}$ on LongBench. For the same eight GovReport inputs it is $6.23\times10^{-7}$.

We replayed this GovReport batch to distinguish overlap of the two bases from its contribution to the represented state. When given the original token sequence, the FP32 update reproduced the greedy predictions at all 3,386 scored positions. A second FP32 update started from the same SVD factors and received the same inputs at every layer and step. We enabled common-space reprojection and the relative innovation cutoff together and kept Gram scaling off in both updates.

Over requests still generating an answer, the largest overlap with the original update was $1.05\times10^{-4}$. The overall peak of 0.9885 occurred after the corresponding request had finished, while its state was still being updated with the end-of-sequence token. With reprojection and the relative cutoff, the peak fell to $6.07\times10^{-7}$ on active requests and $6.62\times10^{-7}$ over the whole batch.

The residual contributes $BU\T E$ to the represented common projection. On active requests, the peak ratio $\|BU\T E\|\F/\|\widehat S\|\F$ was $3.70\times10^{-7}$ for the original update and $2.04\times10^{-7}$ with the safeguards. Across all requests and steps in the replay, the maximum Euclidean distance between the paired head readouts was $4.29\times10^{-7}$. These measurements quantify drift on the batch with the largest final overlap. Both updates used the original layer inputs throughout. Measuring the effect on benchmark quality would require generating answers with the modified update.

\subsection{Qwen3.5-4B evaluation}
\label{app:4b}
We fit the 4B Plane basis on 16 FineWeb-Edu prefixes of 2,048 tokens each. We pool the native readout second moments per value head over groups of three recurrent layers and retain 13 directions. The recurrent state has 32 value heads, with each of the 16 query and key heads shared across two of them. Plane uses the same endpoint fit and coefficient format as on 2B. We evaluate one 4B prompt at a time using the formatting, token limits and scoring rules above.

The StateQuant reference backend (v0.1.1) applies the PACE-4 schedule from \citet{pace} at absolute sequence positions. It rounds at multiples of 256 tokens during prefill and at multiples of eight tokens during cached decoding. It uses symmetric four-bit quantization per value column and per group of 64 key entries, with scales computed in FP32. The packed-format estimate counts those scales in FP16 and allocates 4.25 bits per state element for codes and scales. An eight-token decode buffer adds 0.78125 bits per state element for INT8 keys and values, scales and gate metadata. Across 24 layers and 32 state heads this gives 7,913,472 bytes per request.

\paragraph{SAMSum answer formatting.}
The LongBench v1 \href{https://github.com/THUDM/LongBench/blob/main/LongBench/eval.py}{SAMSum scorer} applies ROUGE-L to the first line of the decoded response. With the original unwrapped few-shot prompt, that line was the literal tag \texttt{<think>} in 187 of 200 dense 4B responses, 187 Plane responses and 191 PACE-4 responses. After the first generated token, decoding stops on either the end-of-sequence token or the token for a single newline. In some responses a single token encoded two newlines after the opening tag, so generation continued past the line used for scoring. The resulting scores were 3.19, 3.14 and 1.75. Parsing the final answer from these same generations before first-line scoring gave 38.37, 37.52 and 36.56, respectively. We assigned zero to tagged responses that ended before a final answer appeared. On dense 2B only one response began with the tag, and parsing changed the score from 37.24 to 37.36.

For the reported 4B comparison we regenerated all 200 dialogues with each method. We formatted the same few-shot content with Qwen's non-thinking chat template. All three methods used the same greedy decoding, 128-token cap, stop tokens and scorer as in the original run. All 600 responses contained text and none contained a reasoning tag. The resulting SAMSum scores were 37.89 for Dense, 37.67 for Plane and 38.40 for PACE-4. Table~\ref{tab:main} combines these scores with the original scores for the other 15 tasks. Using the original SAMSum generations gave 4B LongBench macro scores of 36.269, 36.160 and 36.717, respectively.

\section{Scores by task}
\label{app:tasks}
\noindent\begin{minipage}{\linewidth}\centering\renewcommand{\arraystretch}{.94}
\captionsetup{hypcap=false}\captionof{table}{Task scores on the evaluated 4K inputs, with equal task weights in each macro. Both DRRQR columns use K64 and share the recovered weights. RULER uses official string matching on 500 examples per task. LongBench uses 200, except MultiFieldQA-en (150), LCC (500) and RepoBench-P (500).}\label{tab:tasks}
\begin{minipage}[t]{.483\linewidth}\centering\scriptsize\setlength{\tabcolsep}{2pt}
\begin{tabular}[t]{@{}lrrrrr@{}}\toprule
RULER & Dense & \shortstack{DRRQR\\FP32} & \shortstack{DRRQR\\INT8} & Spectral & Plane\\\midrule
niah\_single\_1 & 100.00 & 100.00 & 100.00 & 100.00 & 100.00 \\
niah\_single\_2 & 99.80 & 100.00 & 100.00 & 99.80 & 99.80 \\
niah\_single\_3 & 99.80 & 100.00 & 100.00 & 99.60 & 99.60 \\
niah\_multikey\_1 & 100.00 & 99.60 & 99.60 & 100.00 & 100.00 \\
niah\_multikey\_2 & 100.00 & 99.60 & 99.60 & 100.00 & 100.00 \\
niah\_multikey\_3 & 99.80 & 99.00 & 98.80 & 99.80 & 99.80 \\
niah\_multivalue & 99.60 & 96.30 & 96.30 & 98.80 & 98.80 \\
niah\_multiquery & 100.00 & 99.85 & 99.90 & 100.00 & 100.00 \\
vt & 99.28 & 96.16 & 95.92 & 98.64 & 98.20 \\
cwe & 97.28 & 96.76 & 96.88 & 97.44 & 96.82 \\
fwe & 93.07 & 88.80 & 88.53 & 93.53 & 92.40 \\
qa\_1 & 78.20 & 74.00 & 73.80 & 77.60 & 77.40 \\
qa\_2 & 54.40 & 50.60 & 50.60 & 54.80 & 55.00 \\
\midrule RULER macro & 93.94 & 92.36 & 92.30 & 93.85 & 93.68\\
\bottomrule\end{tabular}\end{minipage}\hfill%
\begin{minipage}[t]{.502\linewidth}\centering\scriptsize\setlength{\tabcolsep}{2pt}
\begin{tabular}[t]{@{}lrrrrr@{}}\toprule
LongBench & Dense & \shortstack{DRRQR\\FP32} & \shortstack{DRRQR\\INT8} & Spectral & Plane\\\midrule
2WikiMultihopQA & 28.63 & 28.95 & 28.76 & 32.09 & 32.00 \\
GovReport & 28.86 & 28.70 & 28.38 & 28.63 & 28.61 \\
HotpotQA & 35.76 & 31.91 & 32.29 & 35.11 & 34.93 \\
LCC & 38.48 & 46.51 & 46.61 & 39.97 & 40.04 \\
MultiNews & 24.85 & 24.49 & 24.61 & 24.56 & 25.08 \\
MultiFieldQA-en & 48.32 & 48.07 & 47.93 & 48.02 & 48.38 \\
MuSiQue & 17.47 & 14.94 & 15.30 & 17.86 & 17.80 \\
NarrativeQA & 15.37 & 15.05 & 15.39 & 14.36 & 14.34 \\
PassageCount & 6.00 & 6.00 & 6.00 & 4.00 & 4.00 \\
PassageRetrieval-en & 32.00 & 28.50 & 28.50 & 32.00 & 31.50 \\
Qasper & 37.72 & 35.30 & 34.64 & 37.87 & 38.21 \\
QMSum & 20.19 & 20.17 & 19.87 & 19.66 & 19.80 \\
RepoBench-P & 32.83 & 45.61 & 45.56 & 31.68 & 31.39 \\
SAMSum & 37.24 & 38.92 & 39.06 & 36.35 & 36.73 \\
TREC & 70.50 & 69.50 & 69.50 & 70.50 & 70.50 \\
TriviaQA & 84.58 & 82.23 & 82.26 & 84.50 & 84.50 \\
\midrule LongBench macro & 34.925 & 35.303 & 35.291 & 34.823 & 34.863\\
\bottomrule\end{tabular}\end{minipage}
\end{minipage}\par

\medskip
\noindent\begin{minipage}{\linewidth}\centering\renewcommand{\arraystretch}{.94}
\captionsetup{hypcap=false}\captionof{table}{Task scores on Qwen3.5-4B at batch size one. RULER and LongBench follow the scoring and equal-task averaging described in Appendix~\ref{app:protocol}.}\label{tab:tasks-4b}
\begin{minipage}[t]{.483\linewidth}\centering\small\setlength{\tabcolsep}{4pt}
\begin{tabular}[t]{@{}lrrr@{}}\toprule
RULER & Dense & Plane & PACE-4\\\midrule
niah\_single\_1 & 100.00 & 100.00 & 100.00 \\
niah\_single\_2 & 100.00 & 100.00 & 100.00 \\
niah\_single\_3 & 100.00 & 100.00 & 100.00 \\
niah\_multikey\_1 & 100.00 & 100.00 & 100.00 \\
niah\_multikey\_2 & 100.00 & 100.00 & 100.00 \\
niah\_multikey\_3 & 99.80 & 100.00 & 99.20 \\
niah\_multivalue & 100.00 & 100.00 & 100.00 \\
niah\_multiquery & 100.00 & 100.00 & 100.00 \\
vt & 100.00 & 100.00 & 100.00 \\
cwe & 97.32 & 96.46 & 98.84 \\
fwe & 99.60 & 99.53 & 99.60 \\
qa\_1 & 85.60 & 86.00 & 86.60 \\
qa\_2 & 65.20 & 65.00 & 64.60 \\
\midrule RULER macro & 95.96 & 95.92 & 96.06\\
\bottomrule\end{tabular}\end{minipage}\hfill%
\begin{minipage}[t]{.502\linewidth}\centering\small\setlength{\tabcolsep}{4pt}
\begin{tabular}[t]{@{}lrrr@{}}\toprule
LongBench & Dense & Plane & PACE-4\\\midrule
2WikiMultihopQA & 50.31 & 48.75 & 53.05 \\
GovReport & 30.44 & 30.62 & 30.12 \\
HotpotQA & 47.77 & 48.24 & 48.68 \\
LCC & 43.38 & 43.57 & 46.70 \\
MultiNews & 24.13 & 23.90 & 23.65 \\
MultiFieldQA-en & 54.65 & 55.46 & 54.30 \\
MuSiQue & 23.65 & 23.57 & 22.86 \\
NarrativeQA & 19.76 & 19.53 & 19.14 \\
PassageCount & 5.50 & 5.00 & 8.00 \\
PassageRetrieval-en & 35.50 & 36.00 & 35.50 \\
Qasper & 43.11 & 41.48 & 42.69 \\
QMSum & 19.26 & 19.51 & 19.42 \\
RepoBench-P & 43.49 & 43.37 & 39.44 \\
SAMSum & 37.89 & 37.67 & 38.40 \\
TREC & 57.00 & 57.50 & 64.50 \\
TriviaQA & 79.17 & 78.92 & 77.67 \\
\midrule LongBench macro & 38.438 & 38.318 & 39.008\\
\bottomrule\end{tabular}\end{minipage}
\end{minipage}\par
\smallskip
{\footnotesize SAMSum uses the first generated line from the non-thinking chat prompt. Appendix~\ref{app:4b} reports the unwrapped-prompt control.\par}

\end{document}